%% file: main.tex
\documentclass{article}

\usepackage[dblblindworkshop, final]{neurips_2026}
\workshoptitle{2nd Workshop on Agentic AI Benchmarks and Applications for Enterprise Tasks}
\usepackage[utf8]{inputenc}
\usepackage[T1]{fontenc}
\usepackage{hyperref}
\hypersetup{hidelinks,          
  pdftitle={Agentic Search for Deployment-Specific Configuration of Promptable Detectors},
  pdfauthor={Kyeongryeol Go}}
\usepackage{url}
\usepackage{booktabs}
\usepackage{amsmath}             
\usepackage{amsfonts}
\usepackage{nicefrac}
\usepackage{microtype}
\usepackage{graphicx}
\usepackage{tikz}                
\usetikzlibrary{arrows.meta}     
\newcommand{\rffsod}{\mbox{RF20-VL-FSOD}}  

\title{Agentic Search for Deployment-Specific Configuration of Promptable Detectors}

\author{%
  Kyeongryeol Go \\
  Superb AI \\
  \texttt{krgo@superb-ai.com} \\
}

\begin{document}
\maketitle

\begin{abstract}
Promptable detectors accept new target classes without retraining, yet each
deployment still requires its own configuration. This configuration spans
heterogeneous choices such as prompt phrasing, visual exemplars, text and visual negatives, score
calibration, box re-classification, low-rank detector updates, and tiled
inference. Deployment guidance, however, typically prescribes a fixed recipe,
implicitly assuming that deployments fail in similar ways, whereas in our experiments the
failure modes vary across deployments. We therefore formulate configuration as a
search problem and delegate it to an agent. Given a labeled deployment sample
and a target metric, the agent diagnoses the errors of the current configuration,
proposes targeted changes, and adopts a change only when a paired bootstrap on
held-out data supports it. The search consistently improves
performance on a sealed test split across three promptable detectors, by
$+0.05$ to $+0.41$ micro $F_\beta$ on a seven-dataset suite with the primary
detector. The selected recipes also differ for
the same data, indicating that the appropriate configuration depends jointly on the
dataset and the detector. On a twenty-dataset few-shot benchmark, substantial
gains persist under sparse and incompletely annotated supervision. Code is
available in our
\href{https://github.com/gokyeongryeol/agentic-configuration-search}{\textcolor{magenta}{GitHub repository}}.
\end{abstract}

\input{sec12}
\input{sec345}

\bibliographystyle{plainnat}
\bibliography{refs}

\clearpage
\appendix
\raggedbottom
\input{appendix}

\end{document}

%% file: sec12.tex
\section{Introduction}
\label{sec:intro}

A promptable detector changes the cost of adopting computer vision. Because the
model detects objects named in a prompt without task-specific retraining
\citep{li2022glip, liu2024groundingdino, cheng2024yoloworld}, adding a target
class no longer requires fitting a new detector. What remains is the work of
eliciting the right behavior from the model. The class name must be phrased the
way the model expects, and example crops do not always help. A confusable
neighboring class may need to be named so that it can be suppressed, and every
class requires a score threshold.

Guidance for these models usually prescribes a fixed recipe, implicitly
assuming that deployments fail in similar ways. In practice, however, failure
modes vary across deployments: in the first, the class name fails to retrieve
the object at all; in the second, the object is retrieved but scored below any
usable threshold; and in the third, it is scored well but confused with a
neighboring class. Because each failure mode calls for a different repair, a configuration
that helps one deployment need not help another. We therefore treat
configuration as a search problem and assign it to an agent, which receives a
labeled deployment sample and the metric to optimize. The agent searches in
rounds for a \emph{recipe}, that is, a per-deployment configuration assembled from components the detector exposes.

We evaluated this agent on 24 distinct datasets with three promptable
detectors. ZERO \citep{choi2025zero} serves as the primary detector because it
exposes the broadest configuration space of the three. This space includes
cross-image visual exemplars, text and visual negatives, and a cross-modal prompt conversion
module that maps visual exemplars to candidate text prompts.
Grounding~DINO \citep{liu2024groundingdino} and YOLOE \citep{wang2025yoloe}
act as cross-detector controls, each restricted to its supported components.

Our experiments support three findings. First, per-deployment search is useful:
every ZERO deployment in the seven-dataset suite improves on a split that the
search never opens, by $+0.05$ to $+0.41$ micro $F_\beta$. Second, the recipe
depends on the deployment rather than merely on the task, since no component
appears in every recipe and changing the detector while holding the dataset fixed
still changes what the search selects. Third, the search remains useful under
much weaker supervision, on a twenty-dataset few-shot benchmark whose
\texttt{train} and \texttt{valid} splits are annotated only to a per-class
budget. There, the search raises mAP on \texttt{test} from $19.9$ to $28.8$. In micro $F_\beta$,
thirteen of nineteen completed deployments improve and four regress, while the
remaining two adopt no change. In this regime, sparse
holdouts weaken the evidence for selection, and incomplete annotations can count
correct detections as false positives.

Existing promptable detectors expose prompts of several kinds but leave the
resulting configuration to the user \citep{li2022glip, liu2024groundingdino,
minderer2022owlvit, jiang2024trex2, choi2025zero}. The closest work is DetPO
\citep{gare2026detpo}, a black-box prompt optimizer for multimodal LLMs that
reports results on the benchmark and metric we use in \S\ref{sec:audit}. Our
work differs from DetPO in searching a heterogeneous, largely non-textual space
in which every increment must pass a paired-bootstrap adoption gate
(Appendix~\ref{app:related}).

\section{Agentic configuration search}
\label{sec:agent}

The deployment-specific inputs are a labeled sample in the standard detection
format and a target metric, micro $F_\beta$ ($\beta = 1$ in all reported
experiments). Each deployment starts from a fixed set of base category names. The agent may change eight
configuration components, grouped by the failure mode each addresses. When the
class name fails to retrieve the object, the agent may rewrite the phrase
(\emph{prompt alias}) or use example crops as a visual prompt (\emph{visual
exemplar}). When the detector fires on the wrong object, the confusion may be
named in text (\emph{negative text}) or supplied as crops (\emph{negative
visual}). When objects are found but poorly scored, the agent may re-score each
class (\emph{score calibration}), train a separate classifier over predicted
boxes (\emph{re-classification}), or attach low-rank adapters to the detector
(\emph{low-rank adaptation}~\citep{hu2022lora}). When objects are too small, the image may be
sliced for inference (\emph{tiling}). Every component has an \emph{off}
setting that reproduces the current behavior bit-exactly, so that any change is
an increment on the current configuration (details in
Appendix~\ref{app:access}).

\input{fig_loop}

Figure~\ref{fig:loop} illustrates one round of the search. An LLM planner
receives the current recipe, the search history, the allowed settings of each
component, and a structured diagnosis of the errors of the \emph{champion}, the
current best recipe (Appendix~\ref{app:prompt}). The planner then proposes a
small set of targeted candidates, which are built and screened on a development
split (\texttt{fit\_dev}). A candidate replaces the champion only when its
micro $F_\beta$ change over the champion on the holdout is positive. The
one-sided $95\%$ lower bound of a per-image paired bootstrap on that change must
\emph{also} be at or above zero. At most one candidate is adopted per round,
and rejected candidates leave the champion unchanged. The search terminates
after five consecutive rounds without an adoption or after ten rounds, whichever comes first.

Each data split in Figure~\ref{fig:loop} plays a fixed role across rounds.
Every artifact the agent produces derives from \texttt{train} alone, a
constraint enforced by an automated guard. The holdout, which is the dataset's \texttt{valid} split, determines the per-class
score thresholds $\tau_c$ and every adoption decision, and the planner
additionally sees an aggregate of the holdout errors. The holdout is therefore
reused in every round, both to fit the thresholds and to re-test candidates, as
Appendix~\ref{app:gate} details together with the gate. All \texttt{test}
results reported below are instead measured once, after the search stops, on a
sealed split that the loop never opens. 

%% file: fig_loop.tex
%
%
%
%
%
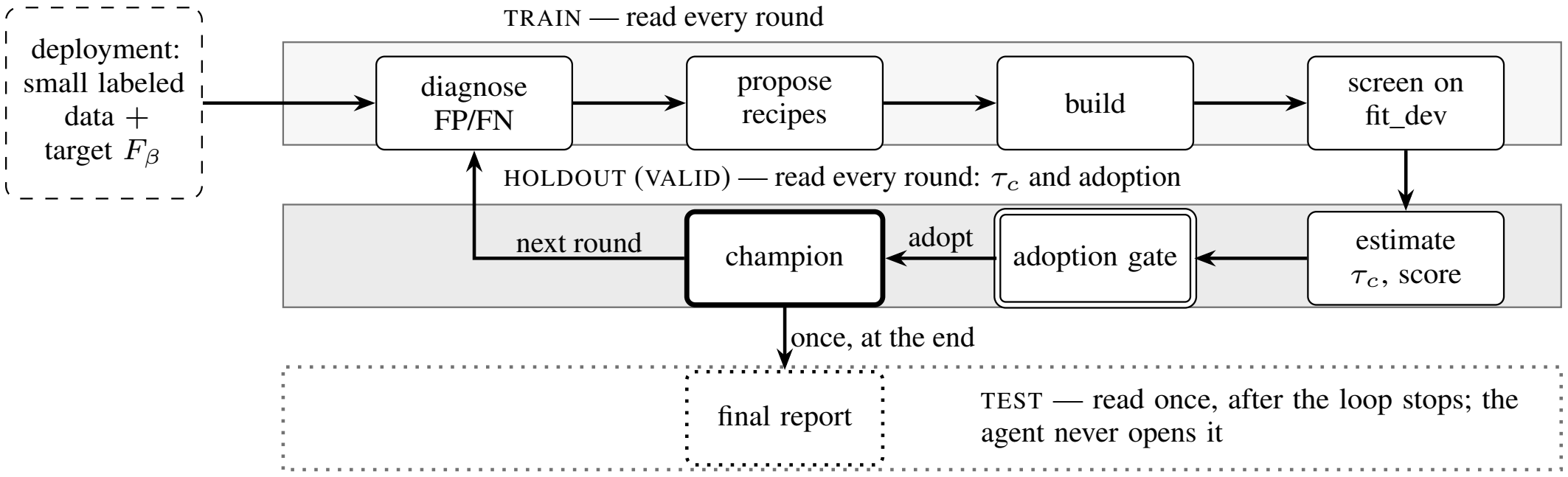
\begin{figure}[!ht]
\centering
\resizebox{\linewidth}{!}{%
\begin{tikzpicture}[
  x=1cm, y=1cm, font=\scriptsize,
  stepbox/.style = {draw, rounded corners=2pt, text width=1.5cm, align=center,
                  minimum height=0.78cm, fill=white, inner sep=2pt},
  gate/.style  = {draw, double, double distance=1pt, rounded corners=2pt,
                  text width=1.5cm, align=center, minimum height=0.78cm,
                  fill=white, inner sep=2pt},
  champ/.style = {draw, very thick, rounded corners=2pt, text width=1.5cm,
                  align=center, minimum height=0.78cm, fill=white, inner sep=2pt},
  once/.style  = {draw, dotted, thick, rounded corners=2pt, text width=1.5cm,
                  align=center, minimum height=0.78cm, fill=white, inner sep=2pt},
  user/.style  = {draw, dashed, rounded corners=3pt, text width=1.5cm,
                  align=center, minimum height=1.6cm, fill=white, inner sep=2pt},
  flow/.style  = {-{Stealth[length=1.8mm]}, thick},
  lab/.style   = {font=\scriptsize, inner sep=1pt},
]

\fill[black!3]  (2.80,  1.50) rectangle (13.50,  2.36);
\draw[black!55] (2.80,  1.50) rectangle (13.50,  2.36);
\fill[black!8]  (2.80,  0.14) rectangle (13.50,  1.00);
\draw[black!55] (2.80,  0.14) rectangle (13.50,  1.00);
\draw[dotted, thick, black!55] (2.80, -1.22) rectangle (13.50, -0.36);

\node[lab, anchor=south west] at (4.60,  2.40)
  {\textsc{train} --- read every round};
\node[lab, anchor=south west] at (4.60,  1.06)
  {\textsc{holdout} (\textsc{valid}) --- read every round: $\tau_c$ and adoption};
\node[lab, anchor=west, text width=4.6cm] at (8.60, -0.79)
  {\textsc{test} --- read once, after the loop stops; the agent never opens it};

\node[user]  (usr)  at ( 1.30,  1.85) {deployment: small labeled data $+$ target $F_\beta$};
\node[stepbox] (diag) at ( 4.40,  1.85) {diagnose FP/FN};
\node[stepbox] (prop) at ( 7.00,  1.85) {propose recipes};
\node[stepbox] (mat)  at ( 9.60,  1.85) {build};
\node[stepbox] (scr)  at (12.20,  1.85) {screen on fit\_dev};
\node[stepbox] (ev)   at (12.20,  0.55) {estimate $\tau_c$, score};
\node[gate]  (gt)   at ( 9.60,  0.55) {adoption gate};
\node[champ] (ch)   at ( 7.00,  0.55) {champion};
\node[once]  (fin)  at ( 7.00, -0.79) {final report};

\draw[flow] (usr)  -- (diag);
\draw[flow] (diag) -- (prop);
\draw[flow] (prop) -- (mat);
\draw[flow] (mat)  -- (scr);
\draw[flow] (scr)  -- (ev);
\draw[flow] (ev)   -- (gt);
\draw[flow] (gt)   -- node[lab, above] {adopt} (ch);

\draw[flow] (ch.west) -- node[lab, above] {next round} (4.40, 0.55)
            -- (diag.south);

\draw[flow] (ch) -- node[lab, right] {once, at the end} (fin);

\end{tikzpicture}%
}
\caption{One round. Prompt material and fitted layers come from \texttt{train} alone, and candidates
are screened on the development split \texttt{fit\_dev}. The holdout sets the
per-class score thresholds $\tau_c$ and decides adoption every round, whereas
\texttt{test} is read once, at the end. FP/FN are false positives and false
negatives.}
\label{fig:loop}
\end{figure}

%% file: sec345.tex
\section{Configuration is deployment-specific}
\label{sec:works}

All ZERO deployments in the seven-dataset suite improve on \texttt{test} over their round-0 baselines, by $+0.05$ to $+0.41$ micro $F_\beta$
(Table~\ref{tab:results}). The gains also hold in threshold-free metrics:
mAP and AP50 rise on all seven deployments (Appendix~\ref{app:marginal}),
so the recipes improve the detections themselves rather than only the operating
point.

\input{tables}

The selected recipes differ substantially across deployments, and only two of
the seven deployments share the same recipe. No component appears in every
recipe, not even low-rank adaptation, which is selected for six of the seven
deployments. The recipes differ
because the deployments fail in different ways. On cell-towers, whose \texttt{test} baseline is
$0.230$ micro $F_\beta$, the class name retrieves the object poorly, and low-rank adaptation provides the dominant gain by raising the scores of poorly retrieved detections. On
aerial-spheres, whose baseline is $0.938$, the remaining error is a confusion among five ball colors, which re-classification addresses.

To test whether configuration also depends on the detector, we repeated the search
with Grounding~DINO and YOLOE on three shared datasets, restricting each detector to the components it supports. All nine deployments improve on \texttt{test}, by
$+0.05$ to $+0.67$ micro $F_\beta$ and by $+3.2$ to $+35.5$ mAP points
(Appendix~\ref{app:detectors}). No dataset receives the same recipe from all three detectors (Table~\ref{tab:detectors}). These differences are interpretable in terms of how
each detector fails. On the two open detectors, much of the error appears to come from detections that exist but are scored incorrectly. Consistent with this, all six
open-detector recipes include score calibration, the component that re-scores
such detections. The appropriate recipe
therefore tracks the deployment, that is, the detector and the dataset together,
rather than the task alone.

\section{Robustness under sparse and incomplete supervision}
\label{sec:audit}

Each dataset in the seven-dataset suite provides a few hundred to a few
thousand training annotations. In practice, a deployment may afford only a few labels per class, without
labeling every object in every image. We therefore also evaluated on the
few-shot detection split of Roboflow20-VL (\rffsod{})
\citep{robicheaux2025rf100vl}, which reflects this setting. The \texttt{train}
and \texttt{valid} splits that the search uses are annotated to a per-class
budget of roughly ten instances rather than exhaustively, whereas \texttt{test}
is not budgeted. We used these annotations as distributed, without pseudo-labeling or
other annotation completion. The benchmark also enables a direct comparison with
DetPO \citep{gare2026detpo}, the closest prior work, which reports results on
it.

With the search procedure unchanged, mAP on \texttt{test} averaged over the twenty
datasets rises from $19.9$ to $28.8$ and AP50 from $34.8$ to $47.7$. In micro
$F_\beta$ on \texttt{test}, thirteen of the nineteen completed deployments
improve, four regress, and two remain at their baselines because they adopt no
change. On the same benchmark and metric, the selected ZERO recipes
reach $28.8$~mAP, compared with $21.6$ and $26.3$ reported for DetPO on Qwen3-VL
and Gemini~3~Pro. Because the underlying models differ, these endpoints compare
complete systems and do not isolate the effect of the search. A more comparable measure is the gain relative to each method's own baseline prompt,
which is $+8.9$, $+9.7$, and $+2.5$~mAP, respectively.

The gate adopts a change only when the holdout supports it, and no champion
in the seven-dataset suite falls below its baseline. On \rffsod{}, however,
four of the nineteen champions regress on \texttt{test} despite their holdout
gains (Table~\ref{tab:regimes}). Two properties of the supervision keep these
gains from transferring. First, because the holdout is budgeted and
\texttt{test} is not, a correct detection of an unlabeled object counts as a
false positive on the holdout but would match a label on \texttt{test}. The gate
and every component mined or fitted from apparent false positives therefore
receive feedback that \texttt{test} contradicts. Second, with roughly ten
annotations per class, the holdout provides weak evidence for separating a genuine
improvement from sampling variation. Appendix~\ref{app:rf20vl} separates the
two effects, although the data do not attribute every regression to
incompleteness alone.

\begin{table}[!ht]
  \centering
  \small
  \setlength{\tabcolsep}{5pt}\renewcommand{\arraystretch}{0.95}
  \caption{Holdout and \texttt{test} behavior across supervision regimes.
    The mean gain on the holdout, the only evidence the gate ever sees, is
    almost identical in the two regimes, whereas the mean gain on \texttt{test}
    is not.
    Holdout means are taken only over the runs that adopted a change,
    because a run that adopts nothing has no gain to report. Regressions, in
    contrast, are counted over all completed runs.}
  \label{tab:regimes}
  \begin{tabular*}{\linewidth}{@{\extracolsep{\fill}}lrrrrrr@{}}
    \toprule
    & Holdout & Completed & Runs that & \multicolumn{2}{c}{Mean gain} & Champions \\
    Regime & annotations & runs & adopted & Holdout & \texttt{test} & that regress \\
    \midrule
        seven-dataset suite    & 308--9{,}340 &  7 &  7 & $+0.234$ & $+0.251$ & 0 \\
        \rffsod{}, 10-shot  & 10 per class & 19 & 17 & $+0.236$ & $+0.098$ & 4 \\
    \bottomrule
  \end{tabular*}
\end{table}

Direct evidence for the completeness effect comes from the three
datasets that the suite also contains in non-budgeted form. For
the same images, the \rffsod{} holdout carries only $23$--$44\%$ of the
suite's annotations, while \texttt{test} carries essentially all of them
(Appendix~\ref{app:datasets}).

\section{Discussion and conclusion}
\label{sec:limitations}

Our evaluation varies datasets, configuration spaces, and detectors, but uses
a single planner throughout. The selected recipes may therefore partly reflect
how this planner proposes changes, and repeating the search with planners of
different capacity would separate that effect from what each deployment
requires. Likewise, the cross-detector experiment tests whether the selected recipe
changes with the detector on only three shared datasets, so how strongly recipes
depend on the detector in general remains open.

The search does not converge to a single recipe across the deployments we tested:
the recipes differ across datasets and, for the same dataset, across detectors. Substantial gains persist under sparse and incompletely
annotated supervision, although the reliability of candidate evaluation then
depends on the amount and completeness of the supervision.  Overall, our results indicate that the appropriate
configuration depends on the deployment, and support searching for it at
deployment time with held-out statistical evidence rather than prescribing it in
advance.

%% file: tables.tex

\begin{table}[!ht]
  \centering
  \small
  \setlength{\tabcolsep}{5pt}\renewcommand{\arraystretch}{0.95}
  \caption{Seven deployments of ZERO, in micro $F_\beta$ on \texttt{test}.
    \emph{95\% LCB} is the one-sided $95\%$ paired-bootstrap lower confidence
    bound on the gain, obtained by applying the gate's per-image bootstrap once,
    post hoc, to \texttt{test}, a split the gate itself never opens. Recipes
    abbreviate the components of \S\ref{sec:agent}: \emph{exemplar} is a visual
    exemplar, \emph{neg.~text} and \emph{neg.~visual} the two negative
    components, \emph{calib.} score calibration, \emph{re-class.}
    re-classification, and \emph{adapt.} low-rank adaptation. $\pm$ is the
    standard deviation of the gain over three repetitions of the search with
    different run seeds.}
  \label{tab:results}
  \begin{tabular*}{\linewidth}{@{\extracolsep{\fill}}lrrrrl@{}}
    \toprule
    Dataset & Base & Champ & Gain & 95\% LCB & Recipe \\
    \midrule
    soccer-players & 0.6030 & 0.9534 & $+0.350{\scriptstyle\,\pm0.008}$ & $+0.299$ & exemplar, calib. \\
    aerial-spheres & 0.9375 & 0.9879 & $+0.050{\scriptstyle\,\pm0.010}$ & $+0.029$ & re-class., adapt. \\
    aquarium       & 0.5906 & 0.7314 & $+0.141{\scriptstyle\,\pm0.022}$ & $+0.104$ & neg.~text, calib., adapt. \\
    water-meter    & 0.6275 & 0.9802 & $+0.353{\scriptstyle\,\pm0.011}$ & $+0.326$ & re-class., adapt. \\
    cell-towers    & 0.2303 & 0.5850 & $+0.355{\scriptstyle\,\pm0.035}$ & $+0.311$ & neg.~text, calib., re-class., adapt. \\
    cable-damage   & 0.2564 & 0.6691 & $+0.413{\scriptstyle\,\pm0.007}$ & $+0.348$ & exemplar, neg.~visual, calib., adapt. \\
    soda-bottles   & 0.8077 & 0.9043 & $+0.097{\scriptstyle\,\pm0.005}$ & $+0.085$ & calib., adapt. \\
    \bottomrule
  \end{tabular*}
\end{table}

\begin{table}[!ht]
  \centering
  \small
  \setlength{\tabcolsep}{5pt}\renewcommand{\arraystretch}{0.95}
  \caption{Recipes selected by the same search on three detectors. No
    dataset receives the same recipe from all three. Abbreviations follow
    Table~\ref{tab:results}. $^{\dagger}$Partial fine-tuning, not low-rank adapters.}
  \label{tab:detectors}
  \begin{tabular*}{\linewidth}{@{\extracolsep{\fill}}llll@{}}
    \toprule
    Dataset & ZERO & Grounding DINO & YOLOE \\
    \midrule
    soccer-players & exemplar, calib.          & calib., re-class. & calib., adapt.$^{\dagger}$ \\
    aerial-spheres & re-class., adapt.         & calib., adapt.    & calib. \\
    aquarium       & neg.~text, calib., adapt. & calib.            & calib. \\
    \bottomrule
  \end{tabular*}
\end{table}

%% file: appendix.tex

\section{Datasets}
\label{app:datasets}

The search is evaluated in three experiments that differ in detector and in label density. The seven-dataset suite runs on ZERO \citep{choi2025zero} and provides the main results, and the cross-detector experiment repeats three of its datasets on two open detectors. The \rffsod{} experiment runs twenty 10-shot datasets on ZERO under budgeted labels. This section describes the datasets of these experiments and how the \rffsod{} labels differ from those of the suite.

\paragraph{Seven-dataset suite.}
Table~\ref{tab:datasets} lists the seven public Roboflow Universe datasets,
used with their original splits. Six are drawn from the workspace underlying
Roboflow~100 \citep{ciaglia2022rf100}, at 2022 export versions and under
CC~BY~4.0. The seventh, water-meter, is the full 10-class dataset, at a 2025 export and
under MIT, from which the \rffsod{} subset of Roboflow100-VL
\citep{robicheaux2025rf100vl} is derived. Table~\ref{tab:basenames} lists the base category names that serve as the round-0 prompts.

\begin{table}[h]
  \centering
  \small
  \caption{The seven datasets. Cells are images / annotations.}
  \label{tab:datasets}
  \begin{tabular}{@{}lrrrr@{}}
    \toprule
    Dataset & Classes & \texttt{train} & \texttt{valid} (holdout) & \texttt{test} \\
    \midrule
    soccer-players  &  3 &  114 / 1{,}402 &  33 /   407 &  16 /   194 \\
    aerial-spheres  &  5 &  318 / 1{,}255 & 104 /   401 &  51 /   207 \\
    aquarium        &  7 &  448 / 3{,}328 & 127 /   909 &  63 /   582 \\
    water-meter     & 10 &  499 / 3{,}224 & 128 /   819 &  73 /   476 \\
    cell-towers     &  1 &  705 / 2{,}905 & 202 /   824 & 101 /   418 \\
    cable-damage    &  2 &  919 / 1{,}057 & 265 /   308 & 134 /   147 \\
    soda-bottles    &  3 & 1{,}547 / 42{,}742 & 486 / 9{,}340 & 216 / 2{,}586 \\
    \bottomrule
  \end{tabular}
\end{table}

\begin{table}[h]
  \centering
  \small
  \setlength{\tabcolsep}{5pt}
  \caption{Base category names used at round~0.}
  \label{tab:basenames}
  \begin{tabular}{@{}lp{0.70\linewidth}@{}}
    \toprule
    Dataset & Base category names used at round~0 \\
    \midrule
    soccer-players & \texttt{soccer ball}, \texttt{player}, \texttt{referee} \\
    aerial-spheres & \texttt{green ball}, \texttt{orange ball}, \texttt{purple ball}, \texttt{red ball}, \texttt{yellow ball} \\
    aquarium       & \texttt{fish}, \texttt{jellyfish}, \texttt{penguin}, \texttt{puffin}, \texttt{shark}, \texttt{starfish}, \texttt{stingray} \\
    water-meter    & \texttt{digit 0}, \texttt{digit 1}, \dots, \texttt{digit 9} \\
    cell-towers    & \texttt{bolted steel plate} \\
    cable-damage   & \texttt{snapped wire strand}, \texttt{melted lump} \\
    soda-bottles   & \texttt{coca-cola}, \texttt{fanta}, \texttt{sprite} \\
    \bottomrule
  \end{tabular}
\end{table}

\paragraph{\rffsod{} benchmark.}
The twenty datasets are the \rffsod{} subset as distributed on HuggingFace
under Apache-2.0,\footnote{\url{https://huggingface.co/datasets/probicheaux/rf20-vl-fsod}}
used with their original splits. The \texttt{train} and \texttt{valid} splits of these datasets are annotated to a per-class budget of about ten instances, whereas
\texttt{test} is not budgeted. The budget limits annotations rather than images,
so an image in \texttt{train} or \texttt{valid} may contain objects that are
left unlabeled. Three of these datasets are few-shot exports of suite datasets,
which lets Table~\ref{tab:budget} measure the effect on the same images.

\begin{table}[h]
  \centering
  \small
  \setlength{\tabcolsep}{5pt}
  \caption{Annotation retention in the \rffsod{} exports, measured on the same images
    against the non-budgeted export of the seven-dataset suite. Cells are annotations
    retained / annotations in that export. \texttt{test} retains essentially all annotations, with small differences
    due to export versions, whereas the splits used by the search do not.}
  \label{tab:budget}
  \begin{tabular}{@{}lrrr@{}}
    \toprule
    Few-shot export & \texttt{train} & \texttt{valid} (holdout) & \texttt{test} \\
    \midrule
    soda-bottles-fs & 30 / 117 \;(25.6\%) &  25 / 110 \;(22.7\%) & 5{,}555 / 5{,}553 \;(100.0\%) \\
    water-meter-fs  & 100 / 568 \;(17.6\%) &  99 / 387 \;(25.6\%) &  444 / 444 \;(100.0\%) \\
    aquarium-c      & 70 / 165 \;(42.4\%) &  60 / 135 \;(44.4\%) &  510 / 510 \;(100.0\%) \\
    \bottomrule
  \end{tabular}
\end{table}

\section{Recipe components}
\label{app:access}

A recipe combines up to eight components, each aimed at a different failure mode of the detector. This section describes what each component changes and how it is implemented on the three detectors, and Table~\ref{tab:components} lists the values each may take.

\begin{table}[h] \centering \small \setlength{\tabcolsep}{4.5pt} \caption{The search space. Each component has an \emph{off} setting that
    reproduces the current behavior exactly.} \label{tab:components}
\begin{tabular}{@{}lll@{}}
  \toprule
  Component & What it changes & Values \\
  \midrule
  Prompt alias        & phrasing of the class in the text prompt   & off / two mining sources \\
  Visual exemplar     & example crops supplied as visual prompt    & off / base / FN-targeted \\
  Negative text       & phrases that suppress a confusion          & off / three mining sources \\
  Negative visual     & crops that suppress a confusion            & off / on ($\times\,\eta$) \\
  Score calibration   & per-class re-scoring of detections         & off / per-class $\omega_c$ \\
  Re-classification   & relabeling of predicted boxes              & off / on \\
  Low-rank adaptation & fine-tuned weights interpolated into the detector & off / $\lambda$ \\
  Tiling              & sliced inference for small objects         & off / slice grid \\
  \bottomrule
\end{tabular} \end{table}

\paragraph{Prompt alias.}
The class name is replaced by a phrase mined from ground-truth crops of the
class. The planner chooses one of two converters that map the crops to text,
ZERO's cross-modal prompt conversion module or an external multimodal model,
\texttt{Qwen3.8-27B-FP8},\footnote{\url{https://huggingface.co/Qwen/Qwen3.8-27B-FP8}}
which also serves as the planner. The open detectors use only the multimodal
model, because the module is specific to ZERO. 

\paragraph{Visual exemplar.}
Ground-truth crops are supplied to the detector as image prompts. Crops are selected for diversity over self-supervised embeddings, either from all ground truth or from objects the current champion \emph{missed}. Grounding~DINO does not accept
image prompts, so this component is searched only on ZERO and YOLOE.

\paragraph{Negative text.}
Phrases that name a confusion are added to the prompt so that the detector
suppresses it. The planner chooses one of three sources for the phrases: the
champion's false positives, \emph{other classes'} ground truth (aimed at
confusion), and false positives that overlap no ground truth (aimed at
background errors). On ZERO, negatives act inside the model through a logit
adjustment similar to that of T-Rex-Omni \citep{zhou2026trexomni}. For a query
with positive logit $\ell^{+}$ and maximum same-category negative logit
$\ell^{-}$, the score becomes
\[
  s = \sigma(\ell^{+})\,\bigl(1 - \gamma \tanh\bigl(\max\{0,\; \kappa\,(\ell^{-} - \ell^{+} + \eta)\}\bigr)\bigr),
  \qquad \eta \in \{0, 0.5, 1, 2, 3\},
\]
where $\gamma = 1$ bounds the suppressed fraction, $\kappa = 1$ sets the
sharpness, and $\eta$ shifts the margin at which suppression begins.  The
offset $\eta$ is searched only when negative visuals are on and is set to $1$
otherwise. On the two open detectors, the phrases come from the multimodal model, and negative text is emulated. The phrases are detected as extra classes, and target detections that overlap them beyond an IoU threshold, searched over $\{0.25, 0.35, 0.5, 0.65, 0.75\}$, are suppressed.

\paragraph{Negative visual.}
Crops from the same three sources are supplied as negative image prompts. On
ZERO they act through the same logit adjustment, with $\eta$ searched over its
grid, and on YOLOE they are emulated as negative text is. This component
requires a visual exemplar, so it is searched only on ZERO and YOLOE.

\paragraph{Score calibration.}
A discriminator estimates the probability $\hat{p}$ that a detection is a true
positive. The discriminator is a gradient-boosted tree model (scikit-learn's
\texttt{HistGradientBoostingClassifier})\footnote{\url{https://scikit-learn.org/stable/modules/generated/sklearn.ensemble.HistGradientBoostingClassifier.html}}
fitted on \texttt{fit\_train} detections labeled by whether they match a
ground-truth box. The model takes as input the detector's embedding of the detection and four features. These are the detection score, the score margin to overlapping detections of other classes, the absolute $z$-score of the box area, and agreement between tiled and untiled inference. Five members trained with different seeds and
subsamples are averaged in logit space and calibrated with isotonic regression.
The probability is blended into the detector's score $s$ per class,
\[
  s' = \sigma\!\left(\operatorname{logit}(s) + \omega_c \operatorname{logit}(\hat{p})\right),
  \qquad \omega_c \in \{0, 0.1, 0.25, 0.5, 1, 2\},
\]
where $\sigma$ is the logistic sigmoid and $\omega_c$ is chosen per class on the
development split. At $\omega_c = 0$ the original score is recovered exactly,
and a non-zero value is kept only if it clears a no-degradation margin. The same
procedure is used on all three detectors.

\paragraph{Re-classification.}
A separate image classifier relabels predicted boxes or rejects them as
background. The classifier is a SigLIP~2 image encoder \citep{tschannen2025siglip2}
(\texttt{siglip2-base-patch16-224})\footnote{\url{https://huggingface.co/google/siglip2-base-patch16-224}}
fine-tuned with low-rank adapters on \texttt{fit\_train} crops. The background class comes from \texttt{fit\_train} detections that cleared the
development-split threshold but matched no ground truth, so that no training
material depends on the holdout. Because the layer can relabel or drop a box but
cannot create one, it cannot recover missed objects. The layer is identical
across all three detectors.

\paragraph{Low-rank adaptation.}
On ZERO, rank-8 adapters are attached to the attention and feed-forward modules,
and on Grounding~DINO to the text-conditioned decoder. On YOLOE, the component
instead fine-tunes the head and the last neck blocks. In every case the weights
are trained on \texttt{fit\_train}, and the tuned weights are interpolated with
the base weights as in WiSE-FT \citep{wortsman2022wiseft},
\[
  \theta(\lambda) = (1 - \lambda)\,\theta_{\text{base}} + \lambda\,\theta_{\text{tuned}},
  \qquad \lambda \in \{0, 0.25, 0.5, 0.75, 1\},
\]
so that $\lambda = 0$ leaves the detector unchanged. 

\paragraph{Tiling.}
The detector runs sliced inference with overlap and non-maximum merging. ZERO
uses two grids, which magnify objects by roughly $1.5\times$ and $2\times$, and
the open detectors use a single $2 \times 2$ grid, which magnifies them by
roughly $1.7\times$.

\paragraph{Proposals and final recipes.}
Table~\ref{tab:axes} shows how often each component was proposed and how many
final recipes in the suite contain it.
\begin{table}[h]
  \centering
  \small
  \caption{How often each component was proposed as a new addition to the
    champion, pooled over the seven runs of the suite, and how many of the seven
    final recipes contain it.}
  \label{tab:axes}
  \begin{tabular}{@{}lrr@{}}
    \toprule
    Component & Proposed & In final recipes \\
    \midrule
    Prompt alias        & 15 & 0 \\
    Visual exemplar     & 56 & 2 \\
    Negative text       & 39 & 2 \\
    Negative visual     & 16 & 1 \\
    Score calibration   & 16 & 5 \\
    Re-classification   & 16 & 3 \\
    Low-rank adaptation & 11 & 6 \\
    Tiling              & 25 & 0 \\
    \bottomrule
  \end{tabular}
\end{table}

\section{Search loop and adoption gate}
\label{app:gate}

Each round turns the planner's proposals into at most one adoption. This
section follows a round in order, from the data each step uses to the rule
that ends the search.

\paragraph{Splits and metric.}
The \texttt{train} split is partitioned once into \texttt{fit\_train} ($80\%$)
and \texttt{fit\_dev} ($20\%$). The holdout is the dataset's own \texttt{valid}
split, and \texttt{test} remains sealed until the search ends. Every score is micro
$F_\beta$ with $\beta = 1$, and a detection matches an annotation at IoU $0.5$.

\paragraph{Screening.}
Each candidate's prompt material and fitted layers are built from
\texttt{fit\_train}. The per-class settings of the candidate, such as the query modality and the tiling configuration, are then chosen on \texttt{fit\_dev} before the candidate
reaches the holdout.

\paragraph{Thresholds.}
The per-class thresholds $\tau_c$ are not searched but are re-estimated on the
holdout for every candidate, so that each candidate, like the champion, is
evaluated at its own thresholds.

\paragraph{Adoption gate.}
A candidate is adopted only if it beats the champion on the holdout and the
one-sided $95\%$ lower bound of a paired bootstrap on that gain is at least
zero. Formally, let $\{(y_i, \hat{y}_i^{\text{champ}},
\hat{y}_i^{\text{cand}})\}_{i=1}^{n}$ be the per-image records on the holdout,
where $y_i$ is the annotation set of image $i$ and $\hat{y}_i^{\text{champ}}$ and
$\hat{y}_i^{\text{cand}}$ are the detections of the champion and the candidate.
We resample images with replacement $B$ times and, in each replicate, recompute
micro $F_\beta$ for both and take the candidate-minus-champion difference
$\Delta$. The candidate is adopted when
\[
  \operatorname{lo}_\alpha(\Delta) \;\ge\; m
  \quad\text{and}\quad
  \bar{\Delta} \;>\; 0 ,
\]
where $\operatorname{lo}_\alpha$ is the $\alpha$ percentile of the bootstrap
distribution, $m$ is a non-negative margin, and $\bar{\Delta}$ is the difference
on the full holdout. In all runs $B = 2000$, $\alpha = 0.05$, and $m = 0$. When
several candidates pass in one round, the one with the largest $\bar{\Delta}$
becomes the new champion. The search stops after five consecutive rounds
without an adoption or after ten rounds.

\paragraph{Caveats.}
Three properties of the gate limit how its interval should be interpreted.
\begin{itemize}\itemsep2pt
  \item \emph{Pairing.} Champion and candidate are resampled on the same images,
    which reduces variation due to image difficulty.
  \item \emph{Fixed thresholds.} $\tau_c$ is held constant across replicates, so
    the interval excludes threshold-selection uncertainty and may be narrower
    than its nominal level suggests.
  \item \emph{Repeated use.} The planner also sees an anonymized aggregate of
    holdout errors, so the holdout shapes which candidates are proposed. Because
    the largest of several passing $\Delta$s is adopted, its recorded value tends
    to overstate the true gain.
\end{itemize}
Because the interval is not corrected for these effects, we use it only to
decide adoptions, and every reported result is measured once on the sealed
\texttt{test} split.

\input{fig_traj}

\paragraph{Search trajectories.}
Figure~\ref{fig:traj} shows how the gate behaved in practice, tracing each run of the suite on the holdout.
Earlier adoptions tend to record larger gains, with a rank correlation of
$-0.556$ between adoption order and recorded gain. A component's adoption-time
gain therefore depends on when it was adopted and can differ from its marginal
contribution to the final recipe.

\section{Planner inputs and example round}
\label{app:prompt}

The planner decides which components to try in each round. Each component is
an axis of the search space, and the prompt refers to components by that name.
This section describes what the planner receives and follows one round from
diagnosis to decision.

\paragraph{Prompt structure.}
The planner, \texttt{Qwen3.8-27B-FP8}, receives one user message per round and
returns either candidate axis settings or a stop signal. Two blocks of the
message are fixed across rounds.
\begin{itemize}\itemsep2pt
  \item \emph{Axis documentation} --- the search space, with each axis's allowed
    values and its dependencies.
  \item \emph{Rules} --- change as few axes as possible per candidate, and mine
    materials from \texttt{train} only. A positive $\Delta$ with a negative lower
    bound is worth one more variant, whereas a clearly negative $\Delta$ is not.
\end{itemize}
The other five blocks are updated every round.
\begin{itemize}\itemsep2pt
  \item \emph{Current champion} --- the axes that are on in the current best recipe.
  \item \emph{Round history} --- past candidates with their outcomes and gate
    statistics.
  \item \emph{Blocked combinations} --- axis combinations already tried, which
    may not be proposed again.
  \item \emph{Error diagnosis} --- error counts by cause and class, plus a capped
    sample of individual errors, each with a one-line description of the crop.
    The prompt states that the sample is a coverage selection, so frequency must
    be read from the counts.
  \item \emph{Axis leverage} --- per axis, how many of this round's errors that
    axis could address.
\end{itemize}

\paragraph{Error causes.}
The diagnosis assigns each error of the champion to one cause. A
\texttt{background} error is a false positive where no object is present, and
\texttt{class\_confusion} is a detection with the wrong class. An object is
\texttt{missed} when nothing detects it, or \texttt{missed\_small} when it is
also small relative to the image. A \texttt{below\_threshold} object is detected
but scored below its class threshold, and a \texttt{localization} error is a
detection whose box does not overlap the object well.

\paragraph{Axis leverage.}
To point the planner at components that could fix the dominant errors, this
block counts, for each axis, the errors whose causes that axis can address. The
table below shows the block for cell-towers round~5, a single-class dataset with
no class confusion.

\begin{center}\small
\begin{tabular}{@{}llr@{}}
  \toprule
  Axis & Causes it covers, with counts & Total \\
  \midrule
  prompt alias        & missed 152 & 152 \\
  visual exemplar     & below\_threshold 970, missed 152 & 1122 \\
  negative text       & background 871 & 871 \\
  negative visual     & background 871 & 871 \\
  score calibration   & below\_threshold 970, background 871 & 1841 \\
  re-classification   & below\_threshold 970 & 970 \\
  low-rank adaptation & below\_threshold 970, localization 859, missed 152 & 1981 \\
  tiling              & missed\_small 299 & 299 \\
  \bottomrule
\end{tabular}
\end{center}

The counts pool \texttt{train} errors with the anonymized holdout aggregate and
change every round. A count indicates how many errors are at stake rather than predicting that the
axis will help, and the prompt presents the block as a hint, not as an
instruction to pick the largest count.

\paragraph{Example round.}
In the next round, cell-towers round~6, the planner proposed three candidates,
each with a written rationale naming the causes it targets
(Table~\ref{tab:round}). The visual-exemplar candidate was refused, the prompt-alias
candidate passed, and the re-classification candidate, which also passed with the
larger $\Delta$, was adopted.

\begin{table}[h]
  \centering
  \small
  \setlength{\tabcolsep}{5pt}
  \caption{cell-towers round~6. \texttt{fit\_dev} is the screening score and
    \emph{Holdout} the score the gate tests. $\Delta$ and \emph{lo} are the paired
    bootstrap's point estimate and one-sided lower bound against the champion
    (holdout $0.5225$). \emph{Refused} candidates fail the gate, and among
    those that pass, the one with the largest $\Delta$ is \emph{adopted}.}
  \label{tab:round}
  \begin{tabular}{@{}lrrrrl@{}}
    \toprule
    Axis the candidate adds & \texttt{fit\_dev} & Holdout & $\Delta$ & lo & Gate \\
    \midrule
    prompt alias      & 0.5545 & 0.5510 & $+0.0285$ & $+0.0090$ & passed \\
    visual exemplar   & 0.5404 & 0.5225 & $\;\;\,0.0000$ & $\;\;\,0.0000$ & refused \\
    re-classification & 0.6004 & 0.5660 & $+0.0435$ & $+0.0277$ & adopted \\
    \bottomrule
  \end{tabular}
\end{table}

\section{Validation and ablation of the suite results}
\label{app:marginal}

The suite results rest on a single search per deployment whose adoptions are
decided on a reused holdout. This section checks whether the gains carry over to \texttt{test}, hold in threshold-free metrics, survive a change of run seed, and reflect a real contribution of each component.

\paragraph{Holdout and \texttt{test}.}
If the gate had overfit the holdout, \texttt{test} scores would fall below
holdout scores. Instead, the champion's \texttt{test} score exceeds its holdout
score on five of seven deployments and trails it by less than $0.002$ on
the other two (Table~\ref{tab:bothsplits}).

\begin{table}[h]
  \centering
  \small
  \setlength{\tabcolsep}{5pt}
  \caption{Baseline and champion on both splits. $\tau_c$ and every adoption
    are determined on the holdout, and \texttt{test} is read once at holdout-fixed
    thresholds. $\pm$ is the standard deviation of the gain over three run seeds.}
  \label{tab:bothsplits}
  \begin{tabular}{@{}lrrrrrr@{}}
    \toprule
    & \multicolumn{3}{c}{Holdout} & \multicolumn{3}{c}{\texttt{test}} \\
    \cmidrule(lr){2-4}\cmidrule(lr){5-7}
    Dataset & Base & Champ & Gain & Base & Champ & Gain \\
    \midrule
    soccer-players & 0.6235 & 0.9419 & $+0.318{\scriptstyle\,\pm0.011}$ & 0.6030 & 0.9534 & $+0.350{\scriptstyle\,\pm0.008}$ \\
    aerial-spheres & 0.8979 & 0.9888 & $+0.091{\scriptstyle\,\pm0.005}$ & 0.9375 & 0.9879 & $+0.050{\scriptstyle\,\pm0.010}$ \\
    aquarium       & 0.5632 & 0.6939 & $+0.131{\scriptstyle\,\pm0.002}$ & 0.5906 & 0.7314 & $+0.141{\scriptstyle\,\pm0.022}$ \\
    water-meter    & 0.6105 & 0.9678 & $+0.357{\scriptstyle\,\pm0.006}$ & 0.6275 & 0.9802 & $+0.353{\scriptstyle\,\pm0.011}$ \\
    cell-towers    & 0.2520 & 0.5846 & $+0.333{\scriptstyle\,\pm0.020}$ & 0.2303 & 0.5850 & $+0.355{\scriptstyle\,\pm0.035}$ \\
    cable-damage   & 0.3279 & 0.6355 & $+0.308{\scriptstyle\,\pm0.025}$ & 0.2564 & 0.6691 & $+0.413{\scriptstyle\,\pm0.007}$ \\
    soda-bottles   & 0.8056 & 0.9058 & $+0.100{\scriptstyle\,\pm0.003}$ & 0.8077 & 0.9043 & $+0.097{\scriptstyle\,\pm0.005}$ \\
    \bottomrule
  \end{tabular}
\end{table}

\paragraph{Threshold-free metrics.}
Micro $F_\beta$ is read at per-class thresholds, so a recipe could raise it by
moving the operating point alone. Table~\ref{tab:map} rules this out: mAP and
AP50, computed over all detections before thresholding, rise on all seven
deployments.

\begin{table}[h]
  \centering
  \small
  \setlength{\tabcolsep}{5pt}
  \caption{mAP and AP50 on \texttt{test}, in percentage points, computed over all
    detections before thresholding. $\pm$ is as in Table~\ref{tab:bothsplits}.}
  \label{tab:map}
  \begin{tabular}{@{}lrrrrrr@{}}
    \toprule
    & \multicolumn{3}{c}{mAP@[.5:.95]} & \multicolumn{3}{c}{AP50} \\
    \cmidrule(lr){2-4}\cmidrule(lr){5-7}
    Dataset & Base & Champ & Gain & Base & Champ & Gain \\
    \midrule
    soccer-players & 5.9 & 41.5 & $+35.5{\scriptstyle\,\pm2.3}$ & 26.4 & 94.3 & $+67.9{\scriptstyle\,\pm4.1}$ \\
    aerial-spheres & 68.6 & 73.2 & $+4.6{\scriptstyle\,\pm2.8}$ & 97.4 & 99.0 & $+1.6{\scriptstyle\,\pm1.7}$ \\
    aquarium       & 37.2 & 45.0 & $+7.8{\scriptstyle\,\pm1.8}$ & 63.6 & 73.6 & $+10.0{\scriptstyle\,\pm2.7}$ \\
    water-meter    & 36.4 & 61.5 & $+25.0{\scriptstyle\,\pm0.4}$ & 62.2 & 98.5 & $+36.3{\scriptstyle\,\pm0.6}$ \\
    cell-towers    & 6.4 & 24.2 & $+17.8{\scriptstyle\,\pm1.3}$ & 15.2 & 55.4 & $+40.3{\scriptstyle\,\pm2.9}$ \\
    cable-damage   & 9.1 & 25.5 & $+16.4{\scriptstyle\,\pm2.0}$ & 28.4 & 73.2 & $+44.8{\scriptstyle\,\pm3.7}$ \\
    soda-bottles   & 47.9 & 56.3 & $+8.4{\scriptstyle\,\pm0.3}$ & 85.8 & 93.1 & $+7.3{\scriptstyle\,\pm0.3}$ \\
    \bottomrule
  \end{tabular}
\end{table}

\paragraph{Run-to-run variation.}
We repeated the seven searches three times with different run seeds and the same
splits, and the $\pm$ entries in Tables~\ref{tab:bothsplits} and~\ref{tab:map}
are standard deviations over these repetitions. The gains are robust: all
twenty-one repetitions improve on \texttt{test} in micro $F_\beta$, by $+0.036$ to
$+0.426$, and twenty also improve in mAP and AP50. The heterogeneity is robust as
well, since every repetition yields five or six distinct configurations across
the seven deployments and none selects a component in all seven. The exact
recipe repeats across the three repetitions only on soda-bottles and water-meter.

\input{fig_marginal}

\paragraph{Per-component marginals.}
The $\Delta$ recorded at adoption compares a component with the champion of its
own round, so it depends on what was adopted before. We therefore also measure each component's marginal contribution to the final recipe. To do so, we remove the component, re-mine the prompt material it invalidates, re-score on the holdout with re-estimated thresholds, and test the loss with the same one-sided paired bootstrap. Table~\ref{tab:marginal} and Figure~\ref{fig:marginal} compare the two quantities, which differ with adoption order. Score calibration, usually adopted in the first round, records a larger adoption-time gain than marginal contribution in four of its five recipes. Low-rank adaptation, usually adopted later, shows the reverse in four of its six. Four of the nineteen components show no detectable marginal
contribution, but pruning them would still leave four distinct configurations,
so the recipes remain heterogeneous without them. These marginals carry three caveats that limit how they should be interpreted.
\begin{itemize}\itemsep2pt
  \item \emph{Dependent components.} Removing visual exemplars also removes the
    negative visuals and exemplar-based queries that depend on them, so rows
    marked $^{*}$ include those.
  \item \emph{No re-fitting.} The surviving layers are not re-fitted, which can
    overstate the cost of removing low-rank adaptation, since the calibrator and
    classifier remain tuned to the adapted detector.
  \item \emph{Fixed recipe.} Each removal keeps the rest of the champion fixed, so
    it measures a component's contribution to this recipe, not what the search
    could have found without it.
\end{itemize}

\begin{table}[h]
  \centering
  \small
  \caption{Adoption $\Delta$ against marginal contribution, per component.
    $^{\dagger}$Marginal contribution not significant at the one-sided
    95\% level. $^{*}$Component could not be removed independently (first caveat above).
    Rows are ordered by marginal contribution within each dataset.}
  \label{tab:marginal}
  \begin{tabular}{@{}llrrr@{}}
    \toprule
    Dataset & Component & Round & Adoption $\Delta$ & Marginal \\
    \midrule
    soccer-players  & visual exemplar      & 2 & $+0.196$ & $+0.213$ \\
                    & score calibration    & 1 & $+0.123$ & $+0.024$ \\
    \addlinespace
    aerial-spheres  & low-rank adaptation  & 7 & $+0.009$ & $+0.020$ \\
                    & re-classification    & 1 & $+0.071$ & $+0.018$ \\
    \addlinespace
    aquarium        & low-rank adaptation  & 6 & $+0.036$ & $+0.105$ \\
                    & score calibration    & 1 & $+0.078$ & $+0.022$ \\
                    & negative text        & 7 & $+0.017$ & $-0.002^{\dagger}$ \\
    \addlinespace
    water-meter     & re-classification    & 2 & $+0.238$ & $+0.236$ \\
                    & low-rank adaptation  & 3 & $+0.075$ & $+0.075$ \\
    \addlinespace
    cell-towers     & low-rank adaptation  & 1 & $+0.245$ & $+0.224$ \\
                    & re-classification    & 6 & $+0.044$ & $+0.065$ \\
                    & score calibration    & 2 & $+0.026$ & $+0.044$ \\
                    & negative text        & 7 & $+0.019$ & $-0.005^{\dagger}$ \\
    \addlinespace
    cable-damage    & low-rank adaptation  & 3 & $+0.057$ & $+0.218$ \\
                    & score calibration    & 1 & $+0.128$ & $+0.040$ \\
                    & negative visual      & 4 & $+0.042$ & $+0.006^{\dagger}$ \\
                    & visual exemplar$^{*}$ & 2 & $+0.081$ & $+0.003^{\dagger}$ \\
    \addlinespace
    soda-bottles    & low-rank adaptation  & 2 & $+0.040$ & $+0.077$ \\
                    & score calibration    & 1 & $+0.055$ & $+0.005$ \\
    \bottomrule
  \end{tabular}
\end{table}

\section{Search across detectors}
\label{app:detectors}

The seven-dataset suite varies the dataset but holds the detector fixed, so it
cannot determine whether a recipe reflects the dataset alone or the dataset together
with the detector. We therefore repeated the search with two open promptable
detectors on three of the seven datasets. This section describes their search
spaces, reports their scores and recipes, and interprets how the recipes differ.

\paragraph{Search spaces.}
The two detectors are Grounding~DINO base \citep{liu2024groundingdino} and YOLOE
\citep{wang2025yoloe}, evaluated on soccer-players, aerial-spheres, and aquarium.
Grounding~DINO does not accept image prompts, so it searches the six components
other than visual exemplars and negative visuals, whereas YOLOE searches all
eight with negatives emulated. The gate, the split protocol, the diagnosis, and the
stopping rule are the same as for ZERO.

\paragraph{Scores.}
Table~\ref{tab:detmap} shows that micro $F_\beta$ rises on all nine deployments,
by $+0.048$ to $+0.670$, and mAP rises by $+3.2$ to $+35.5$ points. The recipes
therefore improve the detections on each model rather than only the operating
point.

\begin{table}[h]
  \centering
  \small
  \setlength{\tabcolsep}{5pt}
  \caption{Scores for the nine cross-detector deployments on
    \texttt{test}, at holdout-fixed thresholds. mAP is computed over all detections
    before thresholding.}
  \label{tab:detmap}
  \begin{tabular}{@{}llrrrrrr@{}}
    \toprule
    & & \multicolumn{3}{c}{micro $F_\beta$} & \multicolumn{3}{c}{mAP} \\
    \cmidrule(lr){3-5}\cmidrule(lr){6-8}
    Detector & Dataset & Base & Champ & Gain & Base & Champ & Gain \\
    \midrule
    ZERO
      & soccer-players & 0.6030 & 0.9534 & $+0.350$ &  5.9 & 41.5 & $+35.5$ \\
      & aerial-spheres & 0.9375 & 0.9879 & $+0.050$ & 68.6 & 73.2 & $+4.6$ \\
      & aquarium       & 0.5906 & 0.7314 & $+0.141$ & 37.2 & 45.0 & $+7.8$ \\
    \addlinespace
    Grounding DINO
      & soccer-players & 0.5801 & 0.8633 & $+0.283$ & 12.1 & 25.7 & $+13.6$ \\
      & aerial-spheres & 0.5703 & 0.9380 & $+0.368$ & 30.6 & 65.4 & $+34.8$ \\
      & aquarium       & 0.7038 & 0.7513 & $+0.048$ & 42.5 & 45.7 & $+3.2$ \\
    \addlinespace
    YOLOE
      & soccer-players & 0.1882 & 0.8579 & $+0.670$ &  0.7 & 27.5 & $+26.8$ \\
      & aerial-spheres & 0.4584 & 0.7392 & $+0.281$ & 30.7 & 57.0 & $+26.3$ \\
      & aquarium       & 0.4071 & 0.5553 & $+0.148$ & 19.6 & 26.0 & $+6.4$ \\
    \bottomrule
  \end{tabular}
\end{table}

\paragraph{Recipes.}
No dataset receives the same recipe from all three detectors. On soccer-players,
for example, ZERO selects a visual exemplar with score calibration,
Grounding~DINO selects score calibration with re-classification, and YOLOE
selects score calibration with detector fine-tuning. YOLOE searched both
image-prompt components but adopted neither, whereas their absence from the
Grounding~DINO recipes follows from its search space.

\paragraph{Calibration on weak detectors.}
Score calibration appears in five of seven ZERO recipes, and on the open
detectors it appears in all six recipes and alone in three. The low baselines of
the open detectors, down to $0.188$ for YOLOE on soccer-players, suggest that
many of their errors are mis-scored detections, which is what calibration
corrects.

\section{Search under budgeted annotations}
\label{app:rf20vl}

The \rffsod{} datasets annotate \texttt{train} and \texttt{valid} only up to
about ten instances per class, so their images can contain unlabeled objects,
whereas \texttt{test} is not budgeted. This section reports the results under
this budget, explains why some champions regress, and compares the results with
DetPO.

\paragraph{Per-dataset results.}
Over the twenty datasets in Table~\ref{tab:rf20vl}, mean \texttt{test} mAP rises
from $19.9$ to $28.8$. Among the nineteen completed runs, thirteen champions
improve in micro $F_\beta$, four regress, and two adopt no change. The twentieth
dataset, gwhd2021, formed no champion because its \texttt{fit\_dev} split, a
single image with one labeled wheat head, produced no matching detection. The
gwhd2021 baseline of $34.6$~mAP therefore enters the means with zero gain.

\begin{table}[h]
  \centering
  \small
  \setlength{\tabcolsep}{4pt}\renewcommand{\arraystretch}{0.95}
  \caption{\rffsod{}, 10-shot. \emph{Hold ann} counts holdout annotations, gains are in
    micro $F_\beta$, and mAP is on \texttt{test}.
    Recipe codes: ex~=~exemplar, al~=~alias, nt~=~negative text,
    nv~=~negative visual, ca~=~calibration, rc~=~re-classification. ``---'' means
    nothing was adopted, and gwhd2021 formed no champion. $^{*}$Champion worse than
    its own baseline on \texttt{test}.}
  \label{tab:rf20vl}
  \begin{tabular}{@{}lrlrrrr@{}}
    \toprule
    Dataset & \makebox[0pt][r]{Hold ann} & Recipe & Hold gain & \texttt{test} gain
      & Base mAP & Champ mAP \\
    \midrule
    actions          &  60 & ex,ca          & $+0.068$ & $+0.090$ & 3.7 & 5.6 \\
    aerial-airport   &  10 & ex,nt,nv       & $+0.083$ & $-0.179^{*}$ & 49.7 & 37.3 \\
    all-elements     &  99 & rc             & $+0.293$ & $+0.129$ & 5.3 & 21.2 \\
    aquarium-c       &  60 & ex,nt,rc       & $+0.235$ & $-0.166^{*}$ & 30.4 & 18.6 \\
    defect-det       &  40 & ex             & $+0.176$ & $+0.221$ & 15.7 & 33.8 \\
    dentalai         &  40 & ex,nv,ca       & $+0.144$ & $+0.017$ & 3.1 & 10.2 \\
    flir             &  39 & nt,ca          & $+0.238$ & $-0.494^{*}$ & 41.2 & 38.4 \\
    lacrosse         &  40 & ex,al          & $+0.210$ & $+0.247$ & 2.5 & 28.7 \\
    wood-defects     &  50 & ex,ca          & $+0.261$ & $+0.095$ & 5.0 & 15.2 \\
    orionproducts    &  77 & ex,al,nv,rc    & $+0.402$ & $+0.201$ & 1.8 & 19.4 \\
    paper-parts      & 190 & al,rc          & $+0.221$ & $+0.157$ & 0.9 & 9.8 \\
    recode-waste     &  59 & ---            & $+0.000$ & $+0.000$ & 48.5 & 48.5 \\
    soda-bottles-fs  &  25 & ---            & $+0.000$ & $+0.000$ & 40.6 & 40.6 \\
    dreidel          &  60 & rc             & $+0.389$ & $+0.412$ & 18.6 & 31.4 \\
    trail-camera     &  20 & al,ca          & $+0.638$ & $+0.446$ & 17.8 & 56.6 \\
    water-meter-fs   &  99 & rc             & $+0.166$ & $+0.039$ & 17.6 & 21.5 \\
    wb-prova         &  30 & ca             & $+0.102$ & $+0.083$ & 36.0 & 38.9 \\
    wildfire-smoke   &  10 & nt             & $+0.115$ & $-0.037^{*}$ & 23.9 & 25.2 \\
    x-ray-id         &  58 & al             & $+0.272$ & $+0.402$ & 0.6 & 39.8 \\
    gwhd2021         &  10 & \emph{no run}  & ---      & ---      & 34.6 & 34.6 \\
    \midrule
    mean (20)        &     &                &          &          & 19.9 & 28.8 \\
    \bottomrule
  \end{tabular}
\end{table}

\input{fig_holdout}

\paragraph{Why champions regress.}
In Figure~\ref{fig:holdout}, every suite deployment improves on \texttt{test},
whereas four \rffsod{} champions regress despite their holdout gains, most
strongly flir at $-0.494$. The budget weakens the holdout as evidence in two
ways.

\emph{Incompleteness.} On the three datasets that also appear in the
seven-dataset suite, the budgeted holdout keeps only $23$--$44\%$ of the
annotations of the non-budgeted export, and \texttt{train} keeps a similar
share. A correct detection of an unlabeled object therefore counts as a false
positive, and every component that learns from false positives inherits this
error. The four regressing runs are exactly the four whose recipes include
negative text, whereas re-classification and calibration each appear in six
recipes, five of which improve. A plausible reason is that negative text acts on
the prompt itself, so material mined from an unlabeled object suppresses that
class everywhere. Because the search chooses negative text adaptively, we report
this as an association rather than a cause.

\emph{Sparsity.} With about ten annotations per class, the holdout also has
little power to separate genuine improvement from sampling variation, so some
gains that pass the gate do not reproduce on \texttt{test}.

Neither property, however, accounts for the regressions on its own.
Wildfire-smoke, whose annotation density shows no sign of the budget, still
regresses by $-0.037$. Across the 17 runs that adopted a change, the drop from
holdout gain to \texttt{test} gain also tracks neither holdout size (Spearman $\rho = -0.15$, $p = 0.56$) nor the ratio
of \texttt{test} to \texttt{train} annotation density ($\rho = 0.01$,
$p = 0.96$). The regressions therefore point to the budgeted regime as a whole
rather than to a dose-response within this benchmark.

\paragraph{Comparison with DetPO.}
On this benchmark and metric, DetPO \citep{gare2026detpo} reports
$11.9 \rightarrow 21.6$~mAP for Qwen3-VL and $23.8 \rightarrow 26.3$ for
Gemini~3~Pro, and our search on ZERO raises it from $19.9$ to $28.8$. The comparison is
contextual, not controlled, because DetPO does not state whether its
aggregate averages over datasets, as ours does, and because our agent optimizes
micro $F_\beta$ instead of mAP. DetPO also optimizes only a prompt on the
budgeted labels, whereas our search fits components on them as well. Within
these caveats, the configured system reaches the higher endpoint, and the two
search effects are of comparable scale.

\section{Search cost}
\label{app:cost}

The search runs once per deployment, and the selected recipe is then served
without further search. This section reports what that one-time search costs on
the seven-dataset suite and on the budgeted benchmark.

\paragraph{Measurement.}
Cost is measured in wall-clock GPU-hours on one A100 and includes the round-0
baseline. The planner, which is called once per round, is excluded. The
soda-bottles run competed for resources in its later rounds, so its cost is
inflated and is excluded from the comparisons below.

\paragraph{Seven-dataset suite.}
Over the remaining six runs in Table~\ref{tab:cost}, the cost rises broadly with
dataset size, from 2.1 GPU-hours for soccer-players, with 114 training images, to 12.9
for cable-damage, with 919. Components that must be fitted add to this cost, and
4.4 of the cable-damage GPU-hours were spent in a single round that trained a
low-rank adapter.

\paragraph{Budgeted benchmark.}
The whole \rffsod{} experiment cost $36.9$~GPU-hours, a median of $1.6$ per
completed run, which is consistent with ten training annotations leaving the
fitted components little to train on. Without resource contention, no suite
deployment required more than 12.9 GPU-hours, and this cost is paid once before
the recipe is served.

\begin{table}[h]
  \centering
  \small
  \caption{Search cost per deployment for the seven-dataset suite. Rounds include
    the round-0 baseline, and Candidates count every proposed recipe.
    $^{c}$Inflated by resource contention in later rounds.}
  \label{tab:cost}
  \begin{tabular}{@{}lrrr@{}}
    \toprule
    Dataset & Rounds & GPU-hours & Candidates \\
    \midrule
    soccer-players &  8 &  2.1 &  20 \\
    aerial-spheres & 11 &  4.0 &  31 \\
    water-meter    &  9 &  6.4 &  22 \\
    aquarium       & 11 &  7.9 &  30 \\
    cell-towers    & 11 &  9.4 &  30 \\
    cable-damage   & 10 & 12.9 &  26 \\
    soda-bottles   &  9 & 39.3\rlap{$^{c}$} &  26 \\
    \midrule
    all seven      & 69 & 82.0 & 185 \\
    \bottomrule
  \end{tabular}
\end{table}

\section{Related work}
\label{app:related}

The search draws on four lines of work: promptable detection, prompt and
configuration search, holdout reuse, and credit assignment. This section
relates it to each in turn.

\paragraph{Promptable detection.}
Promptable detectors expose text prompts \citep{li2022glip,
liu2024groundingdino}, visual exemplars \citep{minderer2022owlvit,
jiang2024trex2}, or several prompt kinds at once \citep{choi2025zero}, and each
leaves per-dataset configuration to its user. Inference-time settings such as
tiling are also effective but are tuned by hand in practice \citep{akyon2022sahi},
and our search configures all of these choices per deployment.

\paragraph{Prompt and configuration search.}
Prompt optimization has been studied as continuous tuning \citep{zhou2022coop}
and as LLM-driven discrete search \citep{zhou2023ape, pryzant2023protegi,
yang2024opro}, and experiment-running agents extend such search to code and
training pipelines \citep{chan2025mlebench, jiang2025aide}. Most closely related to our work, DetPO
\citep{gare2026detpo} performs gradient-free prompt optimization for few-shot
detection on Roboflow100-VL \citep{robicheaux2025rf100vl}. Our work differs in
what is optimized and in how a change is accepted. Our recipe is heterogeneous
and largely non-textual, and every increment must pass a paired-bootstrap
adoption gate rather than improve a single objective.

\paragraph{Holdout reuse.}
Testing many candidates on one holdout risks overfitting it. Our adoption rule
follows work on reusing a holdout for repeated selection
\citep{dwork2015reusable, blum2015ladder}.

\paragraph{Credit assignment.}
The $\Delta$ recorded at adoption is an order-dependent credit assignment, as in
the greedy ablation path used to explain automatically configured algorithms
\citep{fawcett2016ablation, biedenkapp2017ablation}. Averaging a component's
marginal contribution over all insertion orders removes that dependence
\citep{shapley1953value, ghorbani2019datashapley} but requires $2^{K}$
re-measurements for a recipe of $K$ components, which is prohibitive here. We
therefore report adoption-time gains and leave-one-out marginals, two
single-order readings that rank components differently.

%% file: fig_traj.tex
\begin{figure}[h]
  \centering
  \includegraphics[width=\linewidth]{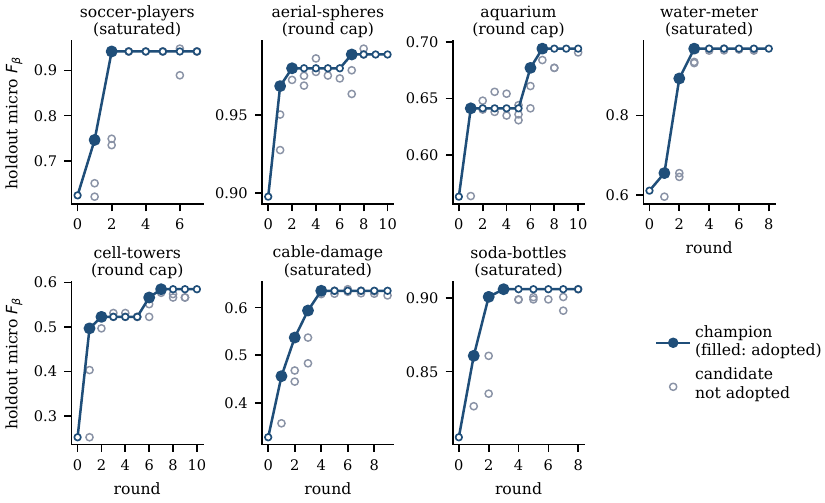}
  \caption{Round-by-round trajectories of the seven runs of the suite on the
    \emph{holdout}, the split that the loop optimizes. Filled markers denote
    adoptions, open markers denote rounds without an adoption, and grey circles
    denote the other evaluated candidates. Panel labels give the stopping reason of
    each run: \emph{saturated} after five consecutive rounds without an adoption,
    \emph{round cap} after ten rounds.}
  \label{fig:traj}
\end{figure}

%% file: fig_marginal.tex
\begin{figure}[tb]
  \centering
  \includegraphics[width=0.62\linewidth]{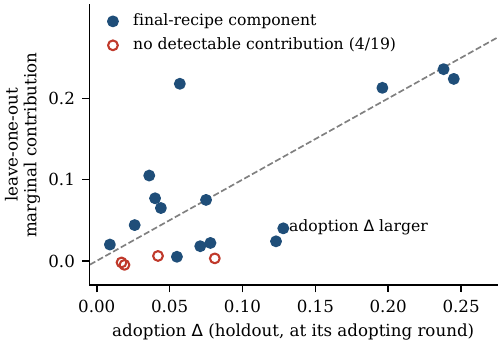}
  \caption{Adoption-time gain against leave-one-out marginal contribution for
    every component of the final recipes in the suite. One reason the two differ is that a
    later component may already cover the errors an earlier one fixed. Open circles
    mark the four components with no detectable marginal contribution.}
  \label{fig:marginal}
\end{figure}

%% file: fig_holdout.tex
\begin{figure}[tb]
  \centering
  \includegraphics[width=0.62\linewidth]{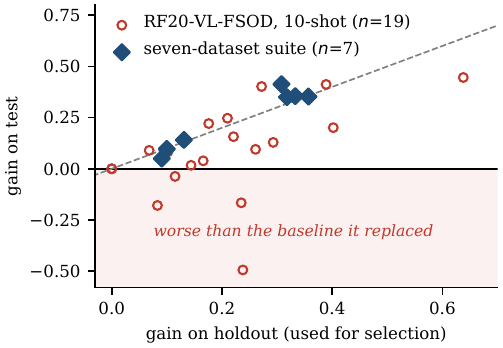}
  \caption{Holdout gain against \texttt{test} gain for the seven-dataset suite
    (diamonds) and the nineteen completed \rffsod{} runs (circles). Points in the
    shaded region regress on \texttt{test}.}
  \label{fig:holdout}
\end{figure}